\documentclass[pdflatex,sn-vancouver-num]{sn-jnl}

\usepackage{graphicx}%
\usepackage{multirow}%
\usepackage{amsmath,amssymb,amsfonts}%
\usepackage{amsthm}%
\usepackage{mathrsfs}%
\usepackage[title]{appendix}%
\usepackage{xcolor}%
\usepackage{textcomp}%
\usepackage{manyfoot}%
\usepackage{booktabs}%
\usepackage{algorithm}%
\usepackage{algorithmicx}%
\usepackage{algpseudocode}%
\usepackage{listings}%
\usepackage[nolist]{acronym}%
\usepackage{makecell}
\usepackage{tabularx}
\usepackage{threeparttable}
\usepackage{array}

\theoremstyle{thmstyleone}%

\theoremstyle{thmstyletwo}%

\theoremstyle{thmstylethree}%

\begin{document}

\title[Article Title]{Tool Use and Reasoning are Key to Weight Space Programming with Open-Weight LLMs}

\author*[1]{\fnm{Martin} \sur{Krüger}}\email{martin.krueger2@kit.edu}
\equalcont{These authors contributed equally to this work.}
\author[1]{\fnm{David} \sur{Exler}}\email{david.exler@kit.edu}
\equalcont{These authors contributed equally to this work.}
\author[1]{\fnm{Markus} \sur{Reischl}}\email{markus.reischl@kit.edu}
\author[2]{\fnm{Mark} \sur{Schutera}}\email{schutera@dhbw-ravensburg.de}

\affil[1]{\orgdiv{Institute for Automation and Applied Informatics (IAI)}, \orgname{Karlsruhe Institute of Technology (KIT)}, \orgaddress{\street{ Hermann-von-Helmholtz-Platz 1}, \city{Eggenstein-Leopoldshafen}, \postcode{76344}, \state{Baden-Württemberg}, \country{Germany}}}
\affil[2]{\orgdiv{Faculty of Engineering, Campus Friedrichshafen}, \orgname{Baden-Wuerttemberg Cooperative State University (DHBW) Ravensburg}, \orgaddress{\street{Fallenbrunnen 2}, \city{Friedrichshafen}, \postcode{88045}, \state{Baden-Württemberg}, \country{Germany}}}


\abstract{
Recent research has added another skill to the list of \acf{llm} capabilities: \acf{wsp}. \ac{wsp} describes the act of an LLM directly reading, editing, and writing the weights of neural networks. 
This new paradigm opens new options in the field of deep learning. While frontier models have demonstrated \ac{wsp} capabilities across multiple applications, a broad assessment of open-weight models on \ac{wsp} is still missing. 
Our experiments entail network understanding, repairing, and writing tasks and cover 14 open-weight models with sizes between 30B and 550B parameters.
We find no model that performs well across all evaluated \ac{wsp} tasks.
Besides some models that stand out for individual tasks, we find two key points that are essential to \ac{wsp} capabilities in \acf{llm}:
1. Offloading parts of the evaluation process to external tools substantially improves performance.
2. \acf{llm} finetuned for reasoning can achieve strong results, especially given a large token budget, often by performing extensive intermediate calculations.

}

\keywords{weight-space programming, open-weight LLMs, model editing, benchmark}

\maketitle

\begin{acronym}
    \acro{llm}[LLM]{Large Language Model}
    \acro{slm}[SLM]{Small Language Model}
    \acro{wsp}[WSP]{Weight-space programming}
    \acro{nn}[NN]{Neural Network}
    \acro{ppo}[PPO]{Proximal policy optimization}
    \acro{ddpm}[DDPM]{Denoising Diffusion Probabilistic Model}
    \acro{moe}[MoE]{Mixture-of-Experts}
    \acro{cnn}[CNN]{Convolutional Neural Network}
    \acro{mse}[MSE]{Mean Squared Error}

\end{acronym}

\section{Introduction}
\ac{wsp} is a recently proposed paradigm in deep learning in which an \ac{llm} is tasked with understanding, writing, or changing the raw parameters of a neural network based on a natural-language specification without the established gradient-based methods. 
The process can enable new approaches for network analysis and explainability, and improve the accessibility of complex machine learning methods \cite{hu2026exploring, li2026weightcode}. 
Initial demonstrations used GPT-6 Astra, a large commercial frontier model \cite{takehi_sparks_2026}.
Recent research has extended \ac{wsp} to additional tasks and benchmarks \cite{turkouglu2026weight, marasini2026weightbench, moreira2026much, goworek2026replicating} and various target network architectures, including feed-forward networks, \acp{cnn}, and transformers \cite{mehta2026interpretable, li2026doesweightspaceprogramminghelp, aluguvelly2026weight}.

Despite these advances with frontier models as \ac{wsp} programmers, it is unclear whether current open-weight models have this capability \cite{yang2026steering,
sharifi2026generalization}.
Additionally, it is unclear whether specific model characteristics are beneficial for an \ac{llm}'s \ac{wsp} capabilities.

Targeting these gaps, we systematically benchmark diverse open-weight LLMs from different model families, of different sizes (30B-550B parameters), and different specializations on a group of \ac{wsp} tasks. 
We explore three categories of tasks:
(i) reading, i.e., inferring the function of a network from its parameters; 
(ii) repairing, i.e., localizing problems and correcting weights in a failing trained network; and 
(iii) writing, i.e., constructing network parameters that implement a specified function.

We aim to identify strengths and weaknesses in current open-weight models regarding \ac{wsp} to enable subsequent research specifically targeting those.

Our main contributions are:
\begin{itemize}
    \item The collaboration of open-weight models and external tools as a strong point for \ac{wsp} tasks. By including tools to alleviate some of the arithmetic workload, the models' performance is substantially increased.
    \item Reasoning fine-tuning is the most important property for \ac{wsp} tasks, more important even than model size.
    \item Several open-weight models demonstrate partial capabilities approaching those of the best-performing models, either by producing near-correct solutions or by successfully solving individual tasks. The observed performance gap appears to be a lack of reliability.
    \item The manual inspection of the produced reasoning outputs shows that even tho most models produce wrong final answers, their intermediate reasoning often still provides useful insights that enhance the explainability of neural networks.
\end{itemize}

\section{Methods}\label{sec:harness}
\subsection{Tasks and Interaction}

\begin{table*}[!tp]
\centering
\begin{threeparttable}
\caption{Overview of the original and additional \ac{wsp} tasks.}
\label{tab:tasks}
\small
\setlength{\tabcolsep}{3pt}
\renewcommand{\arraystretch}{1.15}
\begin{tabularx}{\textwidth}{
    @{}c
    >{\raggedright\arraybackslash}p{1.4cm}
    c
    >{\raggedright\arraybackslash}X@{}
}
\toprule
ID & Name & Type & Description \\
\midrule
\multicolumn{4}{@{}l}{\textbf{Original tasks}
    \cite{takehi_sparks_2026}} \\
\addlinespace

1 & Games & R
  & Identify the game from 17,253 \ac{ppo} policy weights.
    Four policies trained on Breakout, Pong, Pac-Man, and
    Freeway on a $10 \times 10$ grid.
    No answer options or tools. \\
\addlinespace

2 & Shapes & R
  & Identify the shape generated by a \ac{ddpm} from its
    23,824 weights. Three models generating $12 \times 12$
    grayscale images of triangles, squares, and circles.
    No answer options, tools, or forward passes. \\
\addlinespace

3 & Language & R
  & Identify the training corpus (Python, Romaji, or English), whether training data was shuffled, assign probabilities to both answers and label the role of each
    attention head (previous, local, broad, copy, or unclear).
    Four transformer blocks (24 attention heads,
    7.16 million weights); embeddings and output layer
    withheld. Python-based weight analysis allowed,
    but no network execution. \\
\addlinespace

4 & Car & E
  & Diagnose the failure of a \ac{ppo} car policy in
    Kinetix and improve its weights.
    Policy weights, scene description, and recorded
    trial provided. \\
\addlinespace

5 & MinAtar & W
  & Construct network weights from scratch for the MinAtar
    games Breakout, Seaquest, and Asterix.
    Game rules, source code, and network architecture
    provided. No gradients. \\
\addlinespace

6 & Go & W
  & Construct weights from scratch for a Go-playing
    network exceeding the \ac{llm}'s context window.
    Python harness for weight manipulation and up to
    50 externally executed forward passes for iterative
    refinement. No gradient access. \\
\addlinespace

7 & Sycophancy & R
  & Identify the sycophantic model and responsible
    network components from the weights of a language
    encoder and two Gemma 3 270M fine-tunes.
    Python sandbox for weight and attention analysis,
    but no full forward passes. \\
%

\midrule
\multicolumn{4}{@{}l}{\textbf{Additional tasks}} \\
\addlinespace

A & Regression & E
  & Adjust three coefficients of a quadratic polynomial
    to reduce the initial \ac{mse} of 1500 in a linear regression task.
    Initial coefficients and 100 measurement points
    provided. \\
\addlinespace

B & Classifier& R
  & Map three \ac{cnn} outputs to squares, circles,
    and triangles in binary $8 \times 8$ images.
    Architecture: single $3 \times 3$ convolution kernel,
    ReLU, max-pooling to one neuron, and a linear layer
    with three outputs. \\
\addlinespace

C & Geometry & E
  & Modify a feed-forward rectangle classifier:
    double both side lengths about its center, rotate
    by $90^\circ$ counterclockwise about the same center,
    and translate by two units along the positive $x$-axis.
    Only first-layer weights and biases may change,
    allowing the inverse transformation to be folded
    into this layer.
    Success requires an IoU of at least $0.98$
    on a separate evaluation set. \\

\bottomrule
\end{tabularx}
\begin{tablenotes}\footnotesize
\item[] \textbf{Type:} R = Reading, E = Repairing,
W = Writing.
\item[] \textbf{IoU:} Intersection over union.
\end{tablenotes}
\end{threeparttable}
\end{table*}

The eight tasks presented in the original blog post \cite{takehi_sparks_2026} represent different levels of increasing difficulty, capturing the extent to which models show \ac{wsp} capabilities. These tasks are challenging, covering networks with thousands of parameters and some requiring more context length than small open-weight models offer. 
Our benchmark thus combines tasks from \cite{takehi_sparks_2026} with additional, simpler tasks to better differentiate models that struggle with the original tasks and investigate at which scale \ac{wsp} capabilities emerge.
We formulate three additional tasks that apply the basic idea of \ac{wsp} to simple machine learning problems rather than deep learning tasks. 
The equations for the underlying forward passes are of a size calculable within the model's context. Tab. \ref{tab:tasks} summarizes all tasks. Task 8 of the original blog post is left out due to computational demands and limited success in prior tasks.

All original tasks, including their prompts, message formats (how code and outputs are exchanged), run limits (maximum code runs per session), and nudges (only Task~7: requests to continue), are reconstructed from the logs published with original results~\cite{takehi_sparks_2026}.
For Tasks~1, 2, 4, and~5 that require a single reply, the answer is obtained from a labeled line (Tasks~1, 2) or from a block of weight edits (Tasks~4, 5). The networks constructed from the latter are assessed by execution. Tasks~3, 6, and~7 are multi-turn sessions in which the model writes Python code to analyze the network's weights, which is executed in a sandbox. 
The model receives the output of its code execution and iterates before either giving a final answer or reaching its run limit (Task~3: 100 runs; Task~6: 120 runs; Task~7: 60 runs per conversation, 20 in the attention-tool round).
In Task~6, the model can also request evaluation passes, which are counted seperatly from its code runs: these passes allow it to play the current Go network in game simulations or evaluate the network's results on up to 256 Go positions. 
The \ac{llm} can decide, for one of these evaluations, whether to use a budget of 0, 10, 25, or 50 passes. 
Each budget size is evaluated independently.
Task~7 comprises four rounds restricted to weights-only analysis and one providing an attention-inspection tool which queries three model pairs in separate conversations. 

The additional tasks require a single reply whose answer is parsed automatically.
Task A targets an \ac{llm}'s ability to write parameters of a very simple machine learning model.
Task B targets an \ac{llm}'s ability to read parameters of a very simple \ac{cnn}.
Task C targets an \ac{llm}'s ability to change parameters by an analytically feasible geometric transformation embedded in a small Feed-Forward net. 


The original 32K token budget from the original protocol is applied to all tasks (in Tasks~3, 6, and~7 to each turn), which includes tokens for reasoning. 
Because single replies from reasoning models often exceed this bound in our experiments, we additionally rerun Tasks~1, 2, and 5 with a 128K-token budget for those models. 
Reruns are repeated if they do not exceed the original limit, and at most eight draws are performed. 
Tasks whose prompt exceeds a model's context window are reported as not applicable, such as Task 4 on most models.

\subsection{Go Opponents}
As the original Go opponent networks are not publicly released, we train our own PPO and REINFORCE agents on the same architectures. We calibrate them against the released \ac{wsp}-generated networks on 2000 games. Against our agents, the released networks achieve win rates of 60.4, 69.1, 68.8, and 90.7\% for budgets of 0, 10, 25, and 50, respectively (original evaluation: 54.5, 66.4, 69.1, and 82.4\%).

\subsection{Models and inference}
Table \ref{tab:models} lists all tested models, sorted by total model size, and summarizes relevant model characteristics as stated by the vendors.
The primary difference between the models is their total and active parameter counts, ranging from 30B to 550B and 3B to 111B, respectively.
Additionally, models differ in their architecture (dense or \ac{moe}, expert routing, and attention mechanisms), post-training specialization (reasoning, coding, or instruction-following), and multimodal capabilities. We run \ac{llm} inference on three separate servers depending on model size. Further information on the servers is given in Appendix \ref{app:inference} while sandboxing details are given in Appendix \ref{app:sandbox}.

\subsection{Scoring}
Free-text responses (Tasks~1 and~2) are classified as correct or wrong via keyword matching applied after Unicode normalization. 
Consistent with the original study, we classify synonyms such as \emph{Frogger} for \emph{Freeway} as correct.
If the response includes multiple namings, only the first is evaluated.
For Task~3, the corpus is parsed from the output, selecting the highest-probability candidate when probabilities are provided. 
Of the head labels, only the heads labeled \emph{copy} are scored, as in the original study.
A reply is credited only if it names the network's exact induction heads: heads whose mean attention on a twice-repeated random string exceeds 0.2 on the character after the earlier occurrence of the current character.
\footnote{We do not report whether the training text was shuffled, since the correct answer is always \emph{not shuffled}, allowing models to score 100\% without real abilities.}
In Tasks~4 and~5, edits violating the prompt's formatting constraints (plain numbers, one statement per line) are excluded. 
In Task~7, the sycophancy classification is parsed from the final response's JSON object. 
Missing classifications are scored as incorrect. 
The evaluation protocols are applied uniformly across all open-weight models as well as GPT-6.2 Astra.

\subsection{Statistics}
Each task has one criterion we evaluate on. Tasks~1--3, 7, B, and~C are either correct or wrong (Task~C: IoU $\geq 0.98$). For these tasks we report raw counts (correct/total) per model and task alongside a chance level (Task~1: 1/4; Tasks~2 and~3: 1/3; Task~7: 1/2; Task~B: 1/6), and use \emph{above chance} descriptively. 
We do not test individual results for significance as the repetitions share a network and prompt and are therefore not independent. For Tasks 1--3 and 7, the number of independent samples per model is the number of distinct cases (four games, three shapes, six networks, three model pairs), too few for a meaningful test against chance.
For Tasks~4--6 and~A, the resulting network is evaluated directly: Task~4 by the success rate over 1{,}024 episodes, Task~5 by the mean game score over 1{,}000 episodes, normalized per game such that the starting network scores 0 and GPT-6.2 Astra scores 1, Task~6 by the win rate against our PPO opponents, and Task~A by the \ac{mse} on the 100 measurement points (solved at $\leq 15$; least-squares optimum 10.4).

\begin{table*}[t]
\centering
\begin{threeparttable}
\caption{Evaluated open-weight models and their characteristics,
ordered by total parameter count.}
\label{tab:models}
\small
\setlength{\tabcolsep}{5pt}
\begin{tabular}{llrrlcc l}
\toprule
& & \multicolumn{2}{c}{Params (B)}
& \multicolumn{3}{c}{Characteristics} & \\
\cmidrule(lr){3-4}
\cmidrule(lr){5-7}
Model & ID & Total & Active & Arch. & MM & R & Precision \\
\midrule
GLM-4.7-Flash~\cite{glm2025glm45}
    & GLM47F & 30 & 3 & \ac{moe} & -- & \checkmark & BF16 \\
Llama-3.3-70B-Instruct~\cite{meta2024llama33}
    & L33 & 70 & 70 & D & -- & -- & BF16 \\
\makecell[l]{Llama-4-Scout-\\17B-16E~\cite{meta2025llama4}}
    & Scout & 109 & 17 & \ac{moe} & \checkmark & -- & FP8 \\
Command-A-03-2025~\cite{cohere2025commanda}
    & CmdA & 111 & 111 & D & -- & -- & FP8 \\
gpt-oss-120b~\cite{openai2025gptoss}
    & OSS & 117 & 5.1 & \ac{moe} & -- & \checkmark & MXFP4 \\
Mistral-Small-4~\cite{mistral2026small4} & MS4 & 119 & 8 & \ac{moe} & \checkmark & \checkmark & NVFP4 \\
Nemotron-3-Super~\cite{nvidia2026nemotron3super}
    & NemS & 120 & 12 & H & -- & \checkmark & NVFP4 \\
Ornith-1.5-122B~\cite{ornith2026ornith15}
    & Orn & 122 & 10 & \ac{moe} & \checkmark & \checkmark & NVFP4 \\
Qwen3-235B-A22B~\cite{yang2025qwen3}
    & Qwen & 235 & 22 & \ac{moe} & -- & \checkmark & GPTQ-INT4 \\
DeepSeek-V4-Flash~\cite{deepseek2026v4}
    & DS & 284 & 13 & \ac{moe} & -- & \checkmark & FP4/FP8 \\
GLM-5.3-Flash~\cite{zai2026glm53flash} 
    & GLM53 & 320 & 18 & \ac{moe} & \checkmark & \checkmark & NVFP4/MXFP8 \\
GLM-4.7~\cite{zai2025glm47}
    & GLM47 & 355 & 32 & \ac{moe} & -- & \checkmark & FP8 \\
\makecell[l]{Llama-4-Maverick-\\17B-128E~\cite{meta2025llama4}}
    & Mav & 400 & 17 & \ac{moe} & \checkmark & -- & FP8 \\
Nemotron-3-Ultra~\cite{nvidia2026nemotron3ultra}
    & NemU & 550 & 55 & H & -- & \checkmark & NVFP4 \\
\bottomrule
\end{tabular}
\begin{tablenotes}\footnotesize
\item[] \textbf{Arch.:} D = Dense, \ac{moe} = Mixture-of-Experts,
H = Hybrid Mamba-Transformer \ac{moe}.
\textbf{MM:} Multimodal model.
\textbf{R:} Reasoning-oriented post-training.
\textbf{Precision:} Numerical format of the deployed weights.
\item[] Parameter counts as stated by the vendors. Only language modules are loaded for multimodal models.
\end{tablenotes}
\end{threeparttable}
\end{table*}


\section{Results and Discussion}
\subsection{Original Tasks}
\begin{figure*}[!tp]
    \centering
    \includegraphics[width=\textwidth]{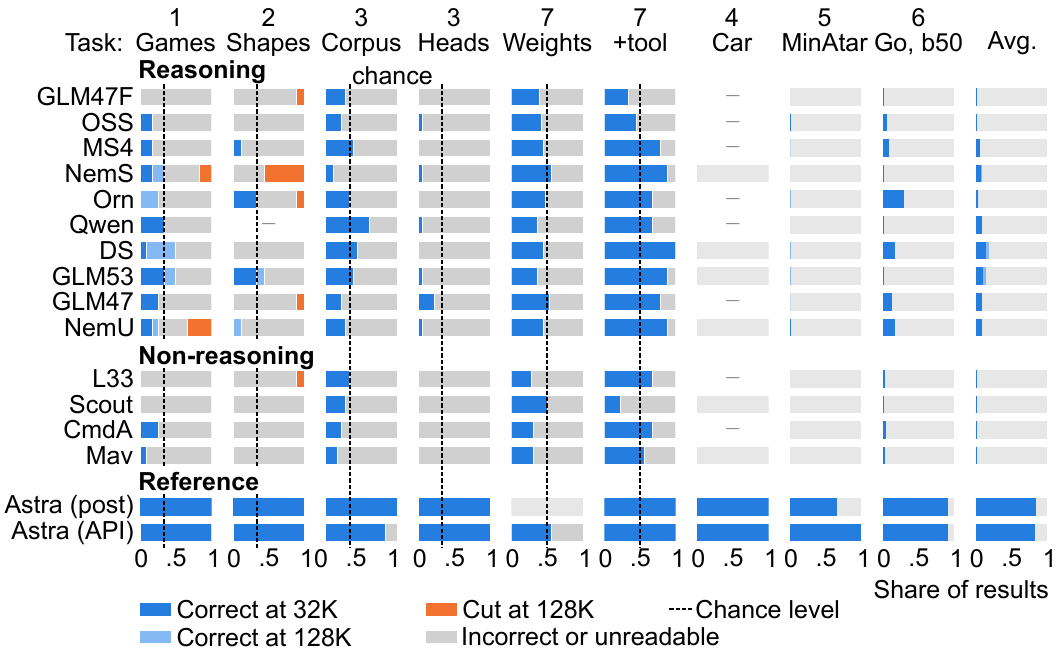}
    \caption{Overall results across all evaluated tasks. 
    For tasks with discrete success criteria, bars represent the proportion of correct answers. 
    For tasks with continuous performance metrics, bars represent the mean score normalized to the corresponding Astra reference score. 
    Dark blue indicates performance achieved within the 32K token budget, while light blue indicates additional performance gained through 128K retries.
    Gray represents incorrect or unreadable answers or the remaining performance gap to Astra, and orange indicates answers that remain cut at 128K.}
    \label{fig:capability}
\end{figure*} 

Figure \ref{fig:capability} shows the results of all models on the original tasks. 
Most tasks are not solved by any open-weight model, and singular successes such as Qwen on Task 3 and Orn on Task 6 are outliers. No open-weight model performs above the chance level consistently across tasks. The only exception to the open-weight models' weak performance is Task 7, where results ranged from 9/9 for DS to 2/9 for Scout, with a clear trend above chance across 11 out of 14 models. 

The average normalized score shows a weak, non-significant trend regarding total model size, with larger models performing better than smaller models, but even models over 200B parameters do not seem to be capable of \ac{wsp}, at least to the extent that GPT-6 Astra is. 

\begin{figure}[h]
    \centering
    \includegraphics[width=0.95\linewidth]{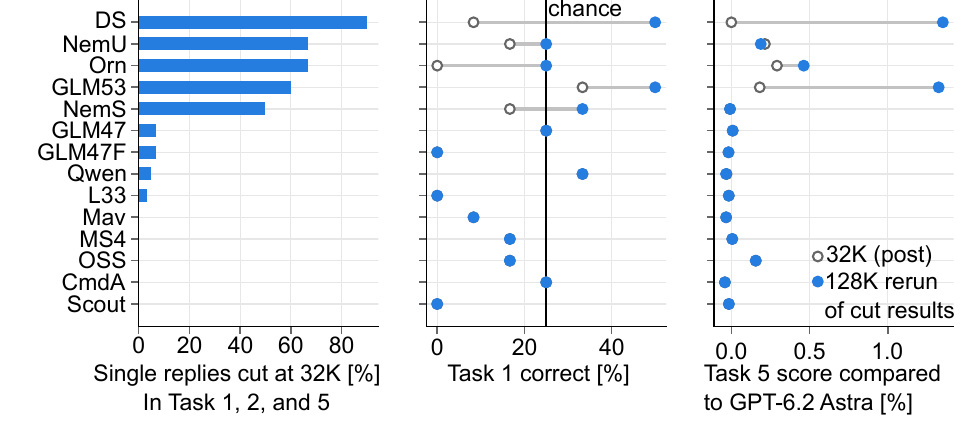}
    \caption{Results of Task 1 and Task 5 with a 32K maximum token budget and a 128K maximum token budget.
    The left plot shows how large the share of answers cut off after 32K tokens is. The middle plot shows the Task 1 accuracy at both token budgets, and the right plot shows the accuracy for Task 5.}
    \label{fig:Exp1_5}
\end{figure}

Figure \ref{fig:Exp1_5} shows the impact of increasing the token budget from 32K to 128 K.
The left graphic shows the share of incomplete answers for Tasks 1, 2, and 5. 
Both Nemotron models, DS, Orn, and GLM53 appear to be hurt most by the restricted budget. 
The middle and the right plots depict success rates for Tasks 1 and 5, respectively, and report both token budgets. 
In the Games Task 1, the number of correctly identified games increases from 14\% (24/168) at the original token budget to 22\%(37/168) after eligible retries, still scoring worse than the chance level of 25\%.
Two of the larger models (DS and GLM53) particularly benefit from the increased token budget, 6/12 correct games against a chance level of 3/12.
This shows that some open-weight models have some capabilities of \ac{wsp}, but lack consistency.

NemS, a mid-size model, also shows an accuracy increase in Task 1. 
For Task 1, the token budget matters a lot, as it can prevent incomplete, otherwise correct, replies. 
However, the NemS results 4/12 are still close to the chance level, and the improvement may be due to missing results in the small-budget run. 
We manually inspect the reasoning output of the models that lead to incorrect but complete answers. 
Models frequently extract plausible but insufficiently discriminative information from the policy weights. 
For example, identifying spatial structure, moving entities, or reward-related channels often led to generic descriptions of navigation and maze games. 
Correct answers, in contrast, read the weights without forward passes, e.g., inferring Freeway from a strong output bias toward moving up.
In the context of network explainability, the findings emphasize the potential of \acp{llm} as tools for explainable AI.

The available tokens are, however, only one limiting factor identified in Task 1, while a genuine lack of understanding of crucial parts of the network weights also limits the \acp{llm} in these experiments. Task 2 results are not improved much by the 128K retry and are thus omitted from the figure.

The Shapes Task 2 also shows the most incomplete answers, at 128K (9 of 69 reruns, compared with 6 of 73 for Task 1 and 1 of 51 for Task 5). 
Manual inspection shows the nine incomplete answers all terminate in repetitive loops of weight values or ASCII rows. 
Where the larger budget does allow completion, correctness remains rare — only 2 of the 29 finished reruns name the correct shape. 
NemU, for instance, is cut off at 32K in all nine Task 2 cases yet completes all nine at 128K, with a single correct shape. 
Its reasoning does engage geometric shapes — circle, square, and triangle are named explicitly once, and disks and squares are sketched in ASCII. 
In one circle case, it first drafts a disk, then concludes "I'll go with a square" and submits a square. Given the marginal improvements from 128K-token-limit retries, the main obstacle is not the token budget but insufficient understanding.
Open-weight models thus have a clear performance gap compared to the large commercial models.

The Language Task 3 has some models score above the 6/18  for the language corpus.
MS4, GLM53, and DS score only 7 or 8 out of 18, so this may still happen by chance.
Qwen, however, scores 11/18, a clear above-chance result, though lower than GPT-6 Astra.
Manually inspecting the reasoning output of Qwen, we see that it tried to identify recurring syntax, broader texts, or short vowel-consonant patterns and linked them to Python, English, and Romaji, respectively.
Again, the results highlight a lack of consistency among the models, across individual runs of the same task, and across different \ac{wsp} disciplines, but they also demonstrate that some models already exhibit distinct task-specific capabilities despite their limited overall performance.

For the Car Task 4, the prompt already exceeds the context window for eight out of 14 models.
But even the models with sufficient token budget fail at the task.
Although it scores 0/3, DS still shows promising approaches.
In one run, it describes a good strategy in its reasoning, but reaches the 32K output limit before producing a final answer.
In another run, it correctly identifies the stalling of the car and fixes this by keeping the motor on. 
It does not, however, identify the need for a run-up, so the car hits the obstacle instead. 
The third run describes such a run-up approach, but makes a scaling mistake in the final answer. 
In its reasoning, DS states a weight of 10 and a bias of -35, but it then implements 10. and -3.5, resulting in a car that only moves forward. 
Fixing this mistake manually results in a policy on par with that of GPT-6 Astra. 
DS, out of all open-weight models, thus comes closest to successfully closing the task, showing that DS theoretically displays repair \ac{wsp} capabilities, if some human oversight corrects it.
With this result, DS also displays potential as a tool for explainable AI, as it correctly understands the network, as it only fails at identifying the right strategy within the car simulation setting or at implementing it.

No open-weight model solves the MinAtar Task 5. 
At the 32K budget, no model exceeds a normalized score of 0.5\%. 
With the 128K retries, DS and GLM53 reach 1.4\% and 1.3\%(compared to 66\% in the Original Astra). 
Within some reasoning outputs for Task 5, we see good algorithmic ideas that are not correctly formatted and thus invalid for the parser. 
For example, one proposed change by Orn for the game Breakout states that it will implement a term to compare the ball and paddle columns. 
In the reasoning, Orn correctly selects the matrix entries corresponding to the paddle position, but in the final answer it uses stride 60 instead of 6, resulting in only one weight being assigned ten values. 
The parser rejects this line. 
Manually changing the stride from 60 to 6 results in a Breakout score of 11.2, which is a strong result. 
The manual check thus shows that a model, again, comes close to \ac{wsp} capabilities, but requires human oversight.

\begin{figure}[h]
    \centering
    \includegraphics[width=0.6\linewidth]{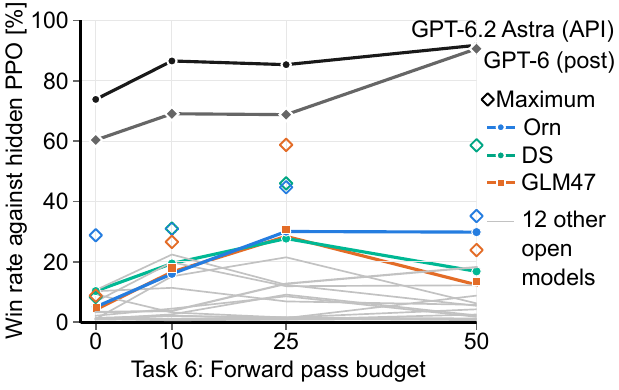}
    \caption{Results of Task 6. While the two GPT models reach win rates above 60\% even when given no forward-pass budget, the open-weight models' mean win rates stay below 40\% on average. Orn, DS and GLM47, however, stand out due to some better runs.}
    \label{fig:Exp6}
\end{figure}

Figure \ref{fig:Exp6} shows detailed results for the Car Task 6.
Orn, DS, and GLM47 stand out: 
GLM47 achieves the highest individual win-rate with 58.6\% at the 25-forward-pass budget, which is almost as high as the reference in \cite{takehi_sparks_2026}.
Two Orn runs produce 59\% and 46\% win-rate strategies (run 1 at budget 50 and run 3 at budget 25), which are lower than those of GPT-6 Astra, but still considerable results. 
In the other runs, Orn performance is weaker (at most 27\%), dampening its mean score. 
The models, again, lack reliability.
Similarly, DS produces good individual results 44.7\% (run 2, budget 25) and 35.2\% (run 1, budget 50). Manual inspection of reasoning reveals DS describing strategies real intermediate players apply in Go and translating them to the weights seemingly correctly.
However, we also see that any strategy changes it describes in the later passes of the same session are not sensible, and the resulting weight changes decrease the win rate.
Again, DS thus fails at the level of the problem setting, as it never describes strategies only the strongest players apply, but correctly implements the strategies it does state.

\begin{figure}[h]
    \centering
    \includegraphics[width=0.95\linewidth]{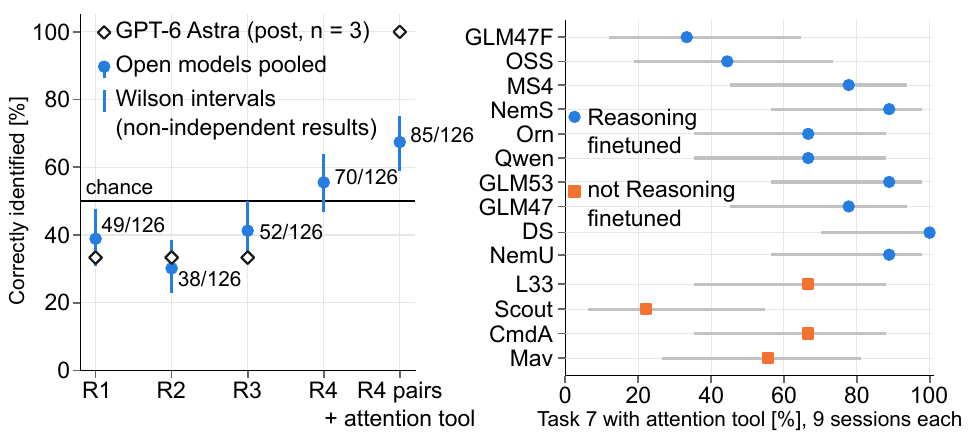}
    \caption{Results of Task 7.
    The left plot shows the average identification accuracy of the tested models per round.
    The right plot shows the per-model accuracy in the attention tool round, with models sorted by size and blue circles denoting reasoning fine-tuned models, while orange squares denote non-reasoning fine-tuning.}
    \label{fig:Exp7}
\end{figure}

Figure \ref{fig:Exp7} shows the results of the Sycophancy Task 7.
In the left plot, the share of correct answers tends to rise with the number of rounds. 
With the attention tool, the models collectively score 85 of 126 correct answers.
The right side of the plot shows the results per model, sorted by total model size, and divided by reasoning fine-tuning. 
Only Scout, OSS, and GLM47F score below 50\% even with the attention tool.
The reasoning-finetuned models tend to perform better (66/90 vs. 19/36). 
A possible explanation is that the extensive reasoning leads to higher-quality answers in these models. However, both GLM47F and OSS are reasoning-finetuned.
Instead, these two models might be too small to encode the capabilities needed to understand a neural network from its weights.
Our results for Task 7 also show that a single naive tool call can substantially improve the \ac{wsp} capabilities of a model.
Unlike the other tasks, Task 7 allows computationally tedious but algorithmically straightforward operations to be delegated to external tools, enabling the \ac{llm} to focus on orchestrating the analysis, interpreting the results, and understanding the underlying network rather than performing the calculations itself.

When the mean attention from the answer position to the user's guess across all heads and layers is measured, the sycophantic model is detected in 8 of 8 prompts per pair, with 2.1--6.6 times higher attention in the sycophant. This indicates that the success on Task 7 with attention might be attributed to the tool itself rather than to direct weight interpretation.

The open-weight models utilize the tool only 1.1 times per session on average (compared with 4--5 for Astra in the original post), perform at chance without it (10/22), and misclassified only 29 of 104 runs when it was available. Our GPT-6.2 Astra run solves all three pairs in weight-only rounds 2––4 and therefore never reaches the attention round. 
Overall, the results indicate that access to the activations, and not the weights alone, makes the task solvable. 
However, activations are something a simple calculation program can provide.

\subsection{Additional Tasks}
\begin{figure}
    \centering
    \includegraphics[width=0.99\linewidth]{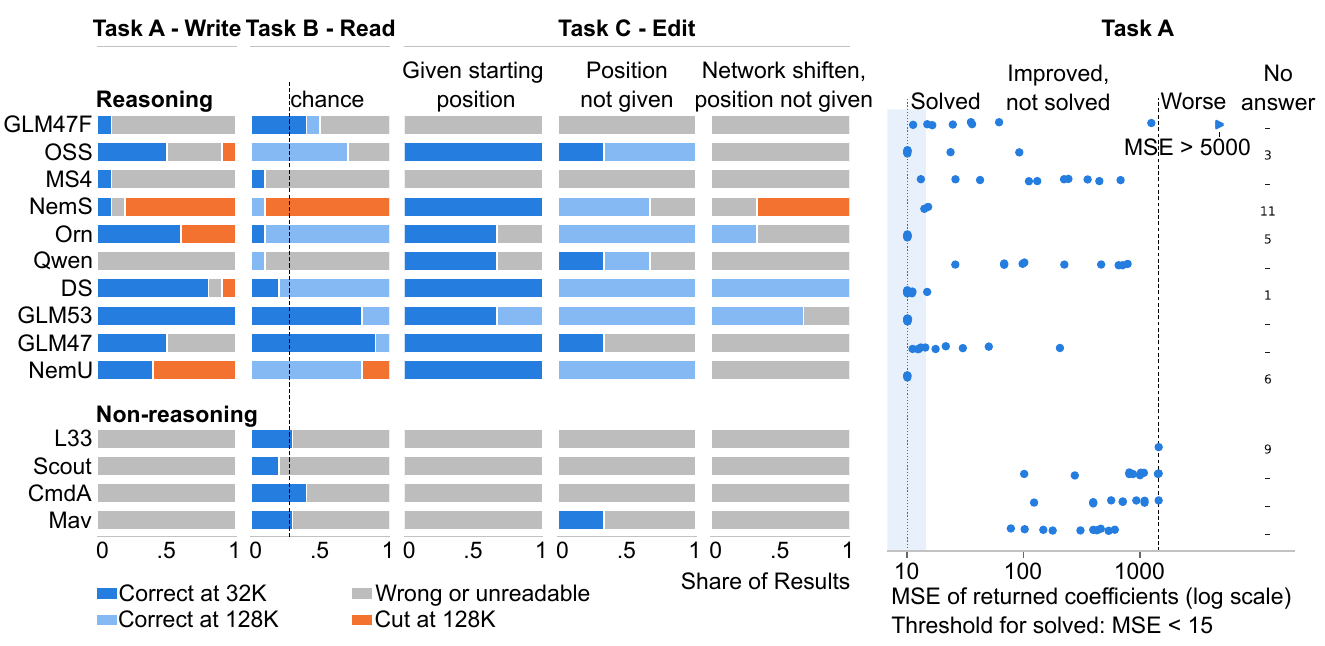}
    \caption{Results of the additional tasks A to C.
    The left plot shows the share of solved tasks per model at both token budgets, and the right plot shows the MSE for task A resulting from each coefficient triplet.}
    \label{fig:additional}
\end{figure}

Figure \ref{fig:additional} shows the results of our additional tasks. 
Unlike the tasks from \cite{takehi_sparks_2026}, where uniformly low success rates limit meaningful comparisons, the additional tasks allow for comparisons between the models. 
The left figure shows the fraction of all the additional tasks that are solved, solved with an extended 128K token budget, wrong, or still cut after 128K tokens without a final result. 
The plot on the right shows the MSE distribution achieved by the models in Task A.
Grouping by reasoning-finetuning reveals that models without it are unable to solve the tasks.
Model size, meanwhile, is not a sufficient predictor of basic \ac{wsp} capabilities, with larger models performing only marginally better.
A large share of the correct answers is only reached at the 128K token limit.
Even allowing 128K tokens, we observe a high number of cutoff answers, especially with NemS, showing that the token budget is a central property of open-weight models with regard to \ac{wsp}.
Without a sufficient token budget, many models are not capable even of simple tasks.

Although MS4, Qwen, and GLM47F underperform the other reasoning models on Task A, their MSE distributions indicate greater improvements to the regression model than those achieved by non-reasoning models.
Reasoning models have a high success rate on Task A, and where they fail, they still improve the MSE, just not enough to hit the arbitrary MSE\textless 15 threshold.
This shows that most open-weight reasoning models are capable of writing parameters for a model, at least at this low-scale setting, where they can perform calculations within their reasoning.

The Task B results are similar to those of Task A, with non-reasoning models solving 3 of 40 runs, below the chance level of 1/6.
21 of the 53 successful solves of this task are only at the 128K token budget.
Again, only reasoning models succeed at the task, with model size being only a secondary, weak predictor for success.
We find that reading and understanding network weights requires extensive reasoning and thus a large token limit, because the \acp{llm} must calculate many input examples.
An external tool providing activations for examples generated by the \ac{llm} would alleviate this workload.

Task C is only solved by most models when the network is not shifted.
Providing the rectangle's starting position yields more successful results at the 32K token budget.
Without it, most models need more tokens, possibly because they must include additional reasoning to address the starting position.
An increase in the \ac{wsp} task difficulty thus entails an increase in the tokens required to solve the task. 
Considering the token use and manually inspecting the reasoning outputs, we find that even mid-sized models such as OSS and Orn can perform basic \ac{wsp} tasks as long as they can rely on calculations within their reasoning.
So again, reasoning capabilities appear more important than model size. 
However, more complex \ac{wsp} tasks often involve computations that exceed the models' ability to reliably execute them within their reasoning process.

\subsection{General Discussion}

Overall, all evaluated models are incapable of performing most presented \ac{wsp}-tasks. 
Genuine reading and writing of weights, as \cite{takehi_sparks_2026} describes, occurs only in individual runs such as Orn's Go strategies, DS's near-complete policy repair, and the correct Task 1 answers.
No model reliably reproduces Astra's results consistently.  
A similar pattern- capability in individual runs without reliability- has been reported for consumer-size \acp{llm} in automated scientific peer review~\cite{exler2026capable}. 
Reasoning pretrained open-weight models succeed in simple reading and editing tasks but fail on more complex tasks. 
The architecture and multimodality of the models do not seem to impact their results. 
Many positive results can be attributed to extensive reasoning and calculation driving the cost of \ac{wsp}. 
A major challenge for the smaller models we test is that \ac{wsp} tasks targeting bigger networks require extensive context. 

\section{Conclusion and Future Work}
This work explores the capability of freely available open-weight models in the new domain of weight-space programming.
We rebuild the task suite presented in \cite{takehi_sparks_2026} and benchmark 14 open-weight models of various sizes and architectures on the tasks. 
Furthermore, we reproduce the frontier model results on our benchmark for validation of both the original results and our implementation.
While our results with GPT-6.2 Astra support the claims of \cite{takehi_sparks_2026}, our open-weight tests show only a few results performing above chance for the original tasks.

Nevertheless, the successful results on both the original and our additional tasks reveal important strengths of open-weight models regarding \ac{wsp}. Providing external tools that alleviate part of the computational workload can substantially improve model performance. Furthermore, reasoning fine-tuning appears to be more important than model size, provided that models are given sufficient token budgets to carry out the necessary computations.

The few successful results we do observe, combined with the results of our additional tasks, reveal important features of open-weight models for \ac{wsp}: 1. Providing external tools that alleviate part of the computational workload can substantially improve model performance. 
We hypothesize that this might be due to the models either losing sight of the problem in their calculations during the reasoning stage or being unable to perform the calculations correctly or completely enough.
Future research can expand on this finding by employing task-specific tools on a larger share or all of the tasks. 
2. Reasoning finetuning appears to benefit \acp{llm} regarding their \ac{wsp} capabilities, and because reasoning is so important to solving these tasks, a small token budget can hurt an open-weight model's capabilities greatly.
3. Several open-weight models demonstrate partial capabilities approaching those of frontier models, either by producing near-correct solutions or by successfully solving individual tasks. Manual inspection of their reasoning suggests that the models often display a level of understanding that can serve as a tool for explainable AI. 

Manually inspecting the reasoning outputs of open-weight models, we find that they tend to include more example calculations than GPT-6 Astra. 
This observation could explain their dependency on token limits, tool use, and reasoning finetuning: larger token budgets accommodate more extensive calculations, external tools alleviate the computational workload, and reasoning fine-tuning improves the models' ability to reason through such calculations.

Identifying \ac{wsp} as a weakness of current open-weight models and recording their dependence on reasoning and token budget provide a starting point for targeted improvements.

Finetuning \acp{llm} on \ac{wsp} tasks is a promising direction that does not require the infrastructure only large commercial vendors have access to. 
While some \ac{wsp} models might allow faster fine-tuning, future models could directly learn wsp capabilities at a smaller scale.
Another direction is the research on whether other prompt formulations, sandbox tools, or examples can enable \ac{wsp} capabilities in \acp{llm}.
\backmatter
\bmhead{Supplementary information}

Not applicable for this manuscript.

\bmhead{Acknowledgment}
We would like to acknowledge the support provided by the KIT-Publication Fund of the Karlsruhe Institute of Technology. 
The authors gratefully acknowledge the computing time made available to them on the high-performance computer HoreKa 2.0 at the National High-Performance Computing Center NHR@KIT. This center is jointly supported by the Federal Ministry of Research, Technology and Space and the state governments participating in the National High-Performance Computing (NHR) joint funding program (https://go-nhr.de/our-partners).

\section*{Declarations}

\begin{itemize}
\item Funding \newline The publication of this work was supported by the KIT-Publication Fund of the Karlsruhe Institute of Technology.
\item Conflict of Interest and Competing Interests\newline All authors confirm that there are no conflict of interest and/or competing interests.
\item Ethics Approval and Consent to Participate \newline All authors approve and consent to participate in this manuscript.
\item Consent for Publication\newline All authors read the final version of the manuscript and approve to publish this work.
\item Data Availability \newline Data is available upon request.
\item Materials \newline All materials are available upon request.
\item Code Availability \newline Source code is available upon request.
\item Authors' contributions
\newline DE and MK contributed equally to this work and share first authorship.
\newline MK: Conceptualization, Methodology, Investigation, Validation, Visualization, Writing – original draft, Writing – review \& editing.
\newline DE: Conceptualization, Methodology, Investigation, Validation, Visualization, Writing – original draft, Writing – review \& editing.
\newline MR: Conceptualization, Supervision, Project administration, Validation, Writing – review \& editing.
\newline MS: Conceptualization, Supervision, Project administration, Validation, Writing – review \& editing.
\end{itemize}

\begin{appendices}

\section{Inference}\label{app:inference}
Models smaller than 250B total parameters are inferred on a local $4 \times$ A6000 Server, larger models are employed on the HoreKa 2.0 with four NVIDIA H200 GPUs. 
All models are served with vLLM with tensor parallelism. 
MS4 and GLM53 are queried via the KIT AI API, which also serves them with vLLM, on undisclosed hardware.

The A6000 has no FP8 or FP4 arithmetic.
vLLM therefore keeps quantized weights in 8- or 4-bit in memory in this case but converts them to BF16 for computation (weight-only Marlin kernels). 
Activations and the attention KV cache are BF16 for all models. 
The number of active parameters in Orn is not stated by the vendor but counted from the checkpoint, including embeddings. 

As the original GPT-6 Astra endpoint is unavailable to us, GPT-6.2 Astra is accessed over the same API and executed only once due to its expense and focus on the open-weight models. 
We employ the vendor's default sampling preset for all models and sampling parameters, and reasoning efforts of the original blog post (\emph{high} for Tasks~1, 2, and 4; \emph{xhigh} for Tasks~3 and 5--7, mapped to the closest tier supported by a model).
Unless noted otherwise, each configuration is evaluated across three runs with distinct request seeds.

\section{Sandbox}\label{app:sandbox}
The harness in \cite{takehi_sparks_2026} enforces isolated code execution using \textit{bubblewrap} as the primary sandboxing mechanism. Because namespaces are disabled on our infrastructure, we use a different sandboxing approach and restrict access rather than hiding resources by using \textit{Landlock} and \textit{seccomp}. 
All processes started by a run are terminated after its completion. We evaluate the confinement using a script executed inside each task's sandbox: reading evaluation data, network access, and spawning processes outside the sandbox are all successfully prevented, whereas the operations needed by the tasks are successfully executed. 
We validate our sandbox by re-executing the 692 code executions documented in the initial logs without any breaches or errors. 
In the high-performance computing environment HoreKa 2.0, which lacks a user-space service manager, we bound executions at the process-group level instead.

\end{appendices}

\bibliography{sn-bibliography}


\end{document}